%% file: paper.tex
\documentclass{article}

\usepackage[T1]{fontenc}
\usepackage{microtype}
\usepackage[dvipsnames]{xcolor}
\usepackage[colorlinks=true,linkcolor=MidnightBlue,citecolor=MidnightBlue,urlcolor=MidnightBlue]{hyperref}

\usepackage[preprint]{icml2027}

\usepackage{newtxmath}
\usepackage{amsmath}
\usepackage{booktabs}
\usepackage{multirow}
\usepackage{array}
\usepackage{graphicx}
\usepackage{enumitem}
\usepackage{float}
\usepackage{tikz}
\usetikzlibrary{arrows.meta,patterns,calc}

\definecolor{placeholder}{RGB}{200,60,30}
\definecolor{verifycolor}{RGB}{160,100,0}
\definecolor{todocolor}{RGB}{120,40,160}
\definecolor{engblue}{HTML}{257DE0}
\definecolor{classfive}{HTML}{00B894}
\definecolor{classfour}{HTML}{008A17}
\definecolor{classthree}{HTML}{6A4CE2}
\definecolor{classtwo}{HTML}{EC4647}
\definecolor{classzero}{HTML}{F2A600}
\definecolor{ink}{HTML}{1F1F1F}
\definecolor{inkgrey}{HTML}{6B6B6B}
\definecolor{rulegrey}{HTML}{B5B5B5}
\definecolor{paneltint}{HTML}{F1F1F1}
\input{macros}

\setlist{nosep,leftmargin=1.2em}
\icmltitlerunning{The Depth Tax: How Looped Language Models Spend Recurrence Across Languages}

\begin{document}

\twocolumn[
  \icmltitle{The Depth Tax: How Looped Language Models\\Spend Recurrence Across Languages}
  \hypersetup{pdftitle={The Depth Tax: How Looped Language Models Spend Recurrence Across Languages},pdfsubject={Preprint}}

  \icmlsetsymbol{equal}{*}
  \setbox0\hbox{\icmlauthor{Harshitha Chollangi}{equal,ind}%
    \icmlauthor{Sri Surya Sameer Vaddhiparthy}{equal,ind}%
    \icmlauthor{SVSLN Surya Suhas Vaddhiparthy}{equal,ind}}
  \icmlaffiliation{ind}{Independent Researcher}
  \begin{center}
    \begin{tabular}{@{}c@{\hspace{1.2em}}c@{\hspace{1.2em}}c@{}}
      \textbf{Harshitha Chollangi}\textsuperscript{*1} &
      \textbf{Sri Surya Sameer Vaddhiparthy}\textsuperscript{*1} &
      \textbf{SVSLN Surya Suhas Vaddhiparthy}\textsuperscript{*1} \\
      \footnotesize\texttt{chollangi.harshitha@gmail.com} &
      \footnotesize\texttt{srisuryasameer@gmail.com} &
      \footnotesize\texttt{suryasuhasv@outlook.com}
    \end{tabular}
  \end{center}
  \icmlcorrespondingauthor{Harshitha Chollangi}{chollangi.harshitha@gmail.com}

  \icmlkeywords{looped language models, recurrent depth, adaptive computation, multilingual, early exit}
  \vskip 0.3in
]

\printAffiliationsAndNotice{\raggedright\icmlEqualContribution}

\begin{abstract}
Looped language models reuse one block of layers a variable number of times, so the depth each
token receives can be raised at test time or cut short by an exit rule. However, these exit rules
were designed and evaluated in English, and whether the depth they grant is shared fairly across
languages has not been examined. To address this, we measure how Ouro-1.4B, Ouro-2.6B, Huginn-0125
and a recurrence-retrofitted Llama spend their loops in 29 languages across six resource classes,
reading every loop through each model's own output head on parallel FLORES+, Belebele and MultiBLiMP
data. On Ouro and Huginn, the loops remove 20--33\% of English sentence loss but 31--71\% for the
other resource classes, shrinking Ouro-2.6B's loss gap to English from $3.9$--$7.8\times$ to
$1.8$--$3.7\times$, and low-resource Latin-script languages converge later on Huginn (loop 10--12
against 6 for English). Loops raise grammaticality in every MultiBLiMP language on Ouro, yet
Belebele comprehension in resource classes 0--2 stays near chance (at most 29\%) at every depth. The
cost appears at exit: at Huginn's default argmax rule, English forgoes 2.5\% of its depth gain and
class-2 languages 6.0\%. Per-language thresholds calibrated on 200 unlabelled sentences reduce the
worst class gap from 2.1\% to 0.45\% for 7\% more compute. A native-head lens further shows that
Ouro passes through English inside every loop rather than across loops.
\end{abstract}

\section{Introduction}
\label{sec:intro}

Based on the classification of \citet{joshi2020state}, only seven of the world's languages, English
among them, enjoy abundant labelled and unlabelled data, while 88\% of the languages they classify
have exceptionally limited resources and are together spoken by about one billion people. The
consequences of this imbalance, however, extend beyond accuracy: tokenisers split the same content
into more pieces in some languages than in others, so the same request costs more to process and
fits less into the context \citep{petrov2023tokenizers,ahia2023cost}. Deployed systems already work
around this imbalance: a multi-agent assistant for rural India, where more than 22 languages are
officially recognised, routes queries through dedicated translation and speech-recognition agents
\citep{vaddhiparthy2025kshemagpt}. Adaptive computation is
designed to spend compute only where an input needs it \citep{allocating2026}. This matters most on
low-power edge hardware, where running a deep model in full on every input is often unaffordable
\citep{rhuthik2024s2p}, and on battery-powered systems, which must schedule work around an
energy budget \citep{kyung2025energy}. Through looped
language models, which reuse one block of layers a variable number of times, the depth each token
receives can be raised at test time or cut short by an exit rule
\citep{geiping2025huginn,zhu2025ouro,mcleish2025retrofit}.

A looped language model applies the same block of layers repeatedly to its own output, rather than
passing the input once through a fixed stack of distinct layers. The decision of when to stop is
made differently by different models. Ouro trains a gate that predicts after each loop whether to
exit \citep{zhu2025ouro}. In contrast, Huginn-0125 exits without any training when its output
distribution stops changing between loops \citep{geiping2025huginn}, and recurrence can also be
retrofitted into an already pretrained model \citep{mcleish2025retrofit}. In every case, the
stopping decision was designed, tuned and evaluated on English text.

\begin{figure}[t]
  \centering
  \resizebox{\linewidth}{!}{\input{figures/fig_idea}}
  \caption{One shared block, two languages and one exit rule}
  \label{fig:idea}
\end{figure}
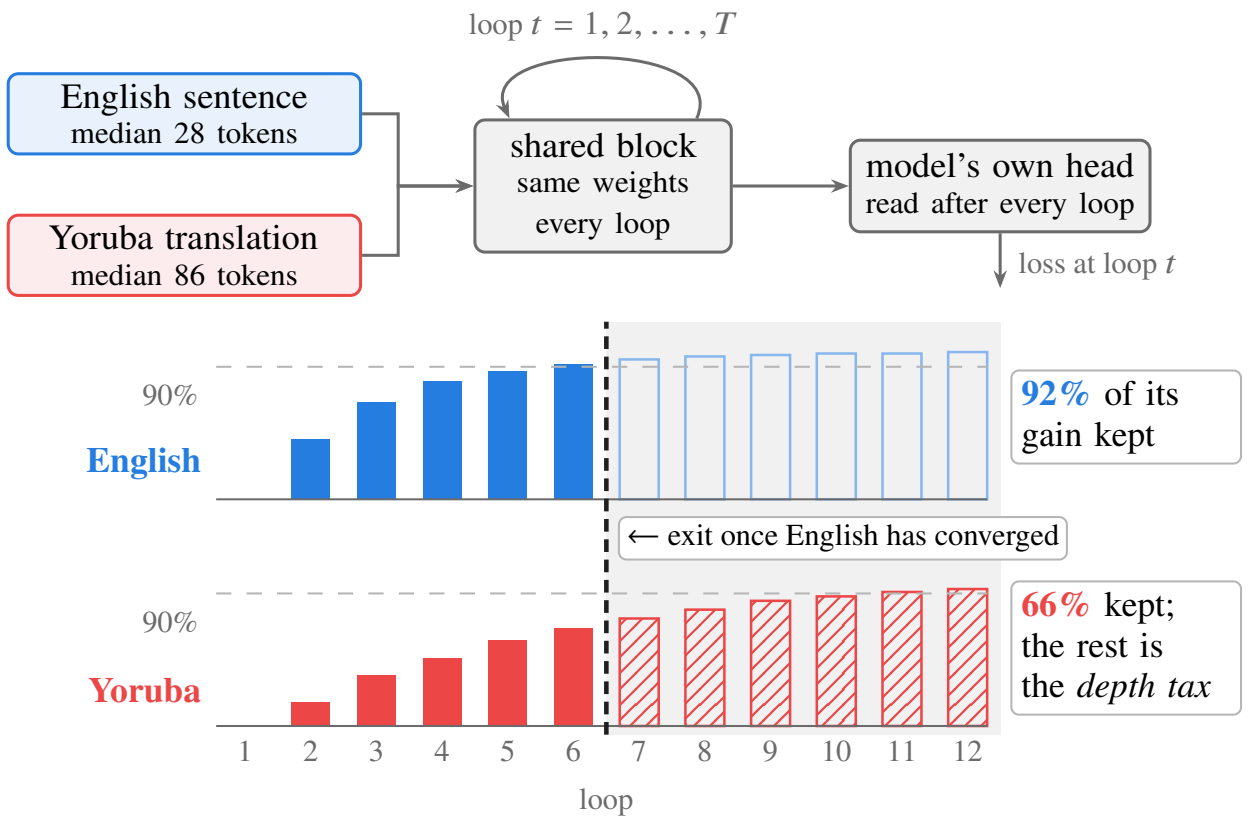

Fig.~\ref{fig:idea} illustrates what this means for a language other than English. The same
FLORES+ sentences are given to Huginn-0125 in English and in Yoruba, where they need a median 28 and
86 tokens, and the share of each language's total depth gain is read after every loop. English
reaches 92\% of its gain by loop 6, whereas Yoruba has reached 66\%. However, an exit rule judged
only on English sees the work as finished at that point. Consequently, stopping there would leave a
third of Yoruba's depth gain unspent while English loses less than a tenth of its own. Closing this
gap requires knowing, language by language, how much depth a model needs and how much its exit rule
grants: a rule that saves compute on average may do so mainly at the expense of the languages that
are already furthest behind.

The advent of test-time compute has reshaped how language models trade cost for accuracy, and
multilingual evaluation is no exception. Recent works have examined how longer generated reasoning
carries over to languages other than English \citep{yong2025crossling,mclm2025}, and the token
premium of non-English text is well documented \citep{petrov2023tokenizers,ahia2023cost}. In the
current work, the non-English FLORES+ sentences need a median 3.4--3.8 times the tokens of their
English originals under the looped models' tokenisers, so every loop granted to them is paid for
several times over. However, compute spent inside the forward pass, chosen by an exit rule, has not
been examined in the same way, and two outcomes are plausible. Under a \emph{depth tax}, less
familiar languages are harder and need more loops to converge, so an exit rule tuned on English
stops them too early. Under \emph{depth futility}, loops only refine what the model already knows,
so the depth curve of an unfamiliar language is flat and an early exit costs it little.

Therefore, it is essential to measure how much depth a looped model needs in each language, and how
much its exit rule grants, before adaptive depth is used to save compute. Separating the two
predictions requires both the total gain from depth and the shape of the gain curve, measured on
parallel text so that every language encodes the same content.

The contributions of the current work are as follows:
\begin{enumerate}[label=\arabic*)]
  \item We measure the depth gain and convergence speed of four looped models in 29 languages
  across six resource classes and 14 scripts, reading every loop through each model's own output
  head, under a protocol pre-registered before the full run.
  \item We separate tokenisation from language through sentence-level parallel loss, a token-level
  regression, a within-language fertility split and within-script contrasts.
  \item We audit learned and zero-shot exit rules against a per-token oracle, and show that a
  per-language threshold calibrated on 200 unlabelled sentences removes most of the resulting gap.
  \item We trace where English appears inside the loops with a native-head lens across loops and,
  for Ouro, across the layers of every loop.
\end{enumerate}
The code and per-token results will be released.

\section{Related Works}
\label{sec:related}

This section presents looped language models and their exit rules, followed by the literature on
multilingual inequality in language models and on the latent language of multilingual models.

\subsection{Looped Language Models and Adaptive Exit}
Several works have shown that reusing a block of layers lets a model trade compute for accuracy at
inference \citep{geiping2025huginn,zhu2025ouro,mcleish2025retrofit}. \citet{geiping2025huginn} have
trained Huginn-0125, which wraps a four-layer recurrent core between a prelude and a coda, with a
randomised number of iterations, and have proposed zero-shot exit criteria based on the change in
its output distribution. \citet{zhu2025ouro} have introduced Ouro, which loops a full layer stack
and trains an exit gate on each loop's state, and \citet{mcleish2025retrofit} have retrofitted
recurrence into pretrained non-looped models. \citet{allocating2026} have studied how recurrent
compute should be allocated in looped models. However, these works evaluate depth and exit on
English benchmarks, and have not considered whether the depth an exit rule grants depends on the
language. In the current work, we audit both learned and zero-shot exit rules in 29 languages.

\subsection{Multilingual Inequality in Language Models}
Multiple works have shown that language models do not serve all languages equally.
\citet{joshi2020state} have grouped the world's languages into resource classes by the data
available for them, which we use to organise the panel. \citet{petrov2023tokenizers} have shown
that tokenisers encode the same content in very different numbers of tokens across languages, and
\citet{ahia2023cost} have shown that commercial models therefore charge more for the same content
in some languages. More recently, \citet{yong2025crossling} and \citet{mclm2025} have studied how
test-time scaling carries over to languages other than English. However, the works measure tokens
and generated reasoning rather than the compute spent inside the forward pass. In the current work,
we measure this latent-depth counterpart and control for tokenisation explicitly.

\subsection{Latent Language and Lens Analyses}
The latent language of multilingual models has been studied through lenses that read intermediate
states as tokens. \citet{wendler2024llamas} have found that Llama-2 decodes to English in its middle
layers when working in other languages, and later work has refined this picture
\citep{schut2025think,lim2025latent,wu2024semantichub,linguamap2026}. \citet{zhu2024mcd} have
exploited language-agnostic layers to skip computation during decoding, the closest work combining
early exit with multilingual behaviour, although it is a decoding method rather than an audit of
depth allocation. For looped models, lens analyses of Huginn have found the plain logit lens
unreliable and the coda lens more faithful \citep{latentcot2025,jacobianlens2026}, and an informal
repository tests whether a newer looped model decodes through English across loop passes
\citep{florez2026looped}. Therefore, we are not aware of prior work that studies multilingual
behaviour or exit fairness in looped language models. In the current work, we read every loop, and
for Ouro every layer of every loop, through the model's own output head.

The rest of the paper is organised as follows. Section~\ref{sec:data} presents the models, languages
and data, followed by the measurement of depth need and depth grant in Section~\ref{sec:method}.
Section~\ref{sec:setup} describes the experimental setup, and Section~\ref{sec:results} elaborates
on the results obtained in the current work, followed by the conclusion and future scope in
Section~\ref{sec:conclusion}.

\section{Models, Languages and Data}
\label{sec:data}

Answering the question of Fig.~\ref{fig:idea} needs three ingredients: looped models whose exit
rules differ, languages that differ in resources but not in content, and tasks that separate a lower
loss from better understanding. This section describes each in turn.

\subsection{Models}
Table~\ref{tab:models} lists the models. Ouro-1.4B and Ouro-2.6B loop a stack of 24 and 48 layers
four times \citep{zhu2025ouro}; Huginn-0125 iterates a four-layer core between a two-layer prelude
and coda and was trained with a mean of 32 iterations \citep{geiping2025huginn}; and \rllama-16
retrofits a six-layer recurrent core into Llama-3.2-1B, trained for 16 iterations
\citep{mcleish2025retrofit}. The three families therefore cover a learned exit gate, zero-shot exit
criteria and recurrence added after pretraining. Two dense models, Qwen3-1.7B-Base and Llama-3.2-1B,
provide the layer-wise analogue for the lens.

Three of the four looped models are English-centric. Ouro was trained on web text, code and
mathematics, with Chinese web text in its first pre-training stage only
\citep{zhu2025ouro}; Huginn on English, code and mathematics; and \rllama\ inherits a
multilingual base with eight official languages, although its recurrence was trained on English.
Every non-English result therefore describes behaviour on languages that reached training only
through leakage, which is exactly the situation in which an English-tuned exit rule is deployed.

\begin{table*}[t]
\centering
\caption{Models evaluated}
\label{tab:models}
\small
\resizebox{\textwidth}{!}{%
\begin{tabular}{@{}llccccl@{}}
\toprule
Model & Type & Params & Trained depth & Exit rule & Vocab & Training-language provenance \\
\midrule
Ouro-1.4B & looped (24 layers $\times$ loops) & 1.4B & 4 loops & learned gate & 49{,}152 & English web; Chinese in stage 1 only \\
Ouro-2.6B & looped (48 layers $\times$ loops) & 2.6B & 4 loops & learned gate & 49{,}152 & as Ouro-1.4B \\
Huginn-0125 & prelude 2 / core 4 / coda 2 & 3.5B & mean 32 steps & zero-shot (KL, argmax, entropy) & 65{,}536 & English, code, maths \\
\rllama-16 & prelude 4 / core 6 / coda 4 & 1.4B & 16 steps & zero-shot & 128{,}256 & multilingual base; English recurrence training \\
\midrule
Qwen3-1.7B-Base & dense, 28 layers & 1.7B & -- & layer-wise lens & 151{,}936 & multilingual \\
Llama-3.2-1B & dense, 16 layers & 1.2B & -- & layer-wise lens & 128{,}256 & multilingual (8 official) \\
\bottomrule
\end{tabular}}
\end{table*}

\subsection{Language Panel}
We use 29 FLORES+ languages \citep{nllb2022} spanning Joshi classes 0--5 and 14 scripts
(Table~\ref{tab:langs}). Latin script appears in every class from 5 down to 1, which separates
resource level from script, and two within-script pairs across classes, Hindi and Nepali in
Devanagari and Russian and Ukrainian in Cyrillic, give additional contrasts. Because the looped
models are English-centric, Joshi class is only a proxy for the exposure each model received. We
therefore add a model-specific exposure measure, the full-depth bits per character on FLORES+.
Class 0 holds one language (Sinhala), so the figures merge classes 0 and 1. Each class keeps the
colour shown in Table~\ref{tab:langs} in every figure, and English is always blue.

\begin{table}[t]
\centering
\caption{Language panel by Joshi resource class}
\label{tab:langs}
\footnotesize
\begin{tabular}{@{}l>{\raggedright\arraybackslash}p{0.80\linewidth}@{}}
\toprule
Class & Languages (FLORES+ code suffix = script) \\
\midrule
\textcolor{classfive}{$\blacksquare$}\,5 & \textcolor{engblue}{\textbf{eng\_Latn}} fra\_Latn deu\_Latn spa\_Latn cmn\_Hans jpn\_Jpan arb\_Arab \\
\textcolor{classfour}{$\blacksquare$}\,4 & rus\_Cyrl ita\_Latn por\_Latn hin\_Deva kor\_Hang vie\_Latn tur\_Latn \\
\textcolor{classthree}{$\blacksquare$}\,3 & ind\_Latn tha\_Thai heb\_Hebr ben\_Beng ukr\_Cyrl \\
\textcolor{classtwo}{$\blacksquare$}\,2 & swh\_Latn amh\_Ethi yor\_Latn hau\_Latn zul\_Latn \\
\textcolor{classzero}{$\blacksquare$}\,1 & tel\_Telu npi\_Deva khm\_Khmr ibo\_Latn \\
\textcolor{classzero}{$\blacksquare$}\,0 & sin\_Sinh \\
\bottomrule
\end{tabular}
\end{table}

\subsection{Datasets}
FLORES+ provides 1{,}012 devtest sentences per language that translate the same English source, so
every language encodes the same content; its dev split supplies the 200 sentences used for
calibration. Belebele \citep{bandarkar2024belebele} asks multiple-choice questions on FLORES
passages, using zho\_Hans for Mandarin, and is scored by length-normalised option log-likelihood,
with chance at 25\%. MultiBLiMP \citep{jumelet2025multiblimp} pairs grammatical and ungrammatical
sentences and covers 14 of the panel languages (eng, fra, deu, spa, arb, rus, ita, por, hin, tur,
heb, ben, ukr, amh), from 21 pairs for Bengali to 3{,}832 for Russian. FLORES+ thus measures loss,
Belebele comprehension and MultiBLiMP grammatical competence, so that a gain in one can be checked
against the other two.

\section{Measuring Depth Need and Depth Grant}
\label{sec:method}

\begin{figure*}[t]
  \centering
  \resizebox{\textwidth}{!}{\input{figures/fig_pipeline}}
  \caption{Measuring depth need and depth grant}
  \label{fig:pipeline}
\end{figure*}
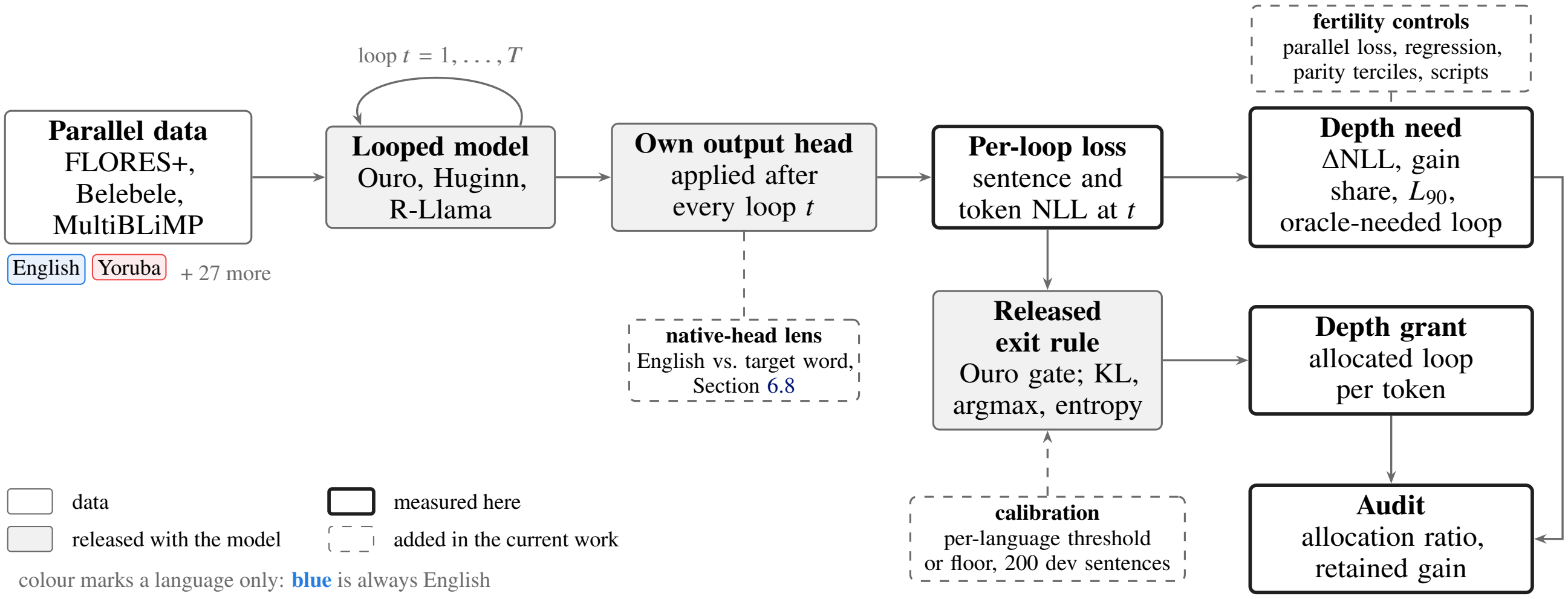

Fig.~\ref{fig:pipeline} summarises the measurement. Each sentence passes once through the deepest
loop, every loop is read through the model's own output head, and the resulting per-loop losses
yield both the depth a language needs and the depth an exit rule grants it. This section follows
the pipeline from left to right and closes with the controls for tokenisation and the lens.

\subsection{Per-Loop Readout}
Each looped model already maps every loop's state to a distribution over tokens: Ouro's head reads
the normalised per-loop state, and the coda of Huginn and \rllama\ can be applied to any iterate. In
all three architectures the state after loop $t$ depends only on loops up to $t$, so a single pass
at the deepest loop yields every shallower readout. We confirmed this numerically before the sweep,
with a maximum token-NLL difference of 0 for all three models. Huginn and \rllama\ start from a
random initial state, which is drawn from a per-sentence seed so that results are reproducible and
independent of batching.

\subsection{Depth Need}
For each sentence $s$ and loop $t$, $\sentnll_t(s)$ is the sentence-summed negative
log-likelihood read after loop $t$. Summing over the sentence, rather than averaging over tokens,
removes the effect of token count, because every language encodes the same content. With
$\sentnll_t$ the mean over sentences, we define
\begin{align}
\dnll &= \sentnll_1 - \sentnll_T,\qquad \text{gain share} = \dnll/\sentnll_1,\\
\Lninety &= \min\{t : \sentnll_1 - \sentnll_t \ge 0.9\,\dnll\},
\end{align}
where $T$ is the model's trained depth (4 for Ouro, 32 for Huginn and 16 for \rllama). The gain
share asks how much of the first-loop loss the loops remove, and $\Lninety$ asks how quickly they
remove it. For the pair of Fig.~\ref{fig:idea}, Huginn's English sentence loss falls from 134.2
nats at loop 1 to 89.5 at loop 32, a gain share of 0.33 reached to 90\% at loop 6, whereas Yoruba
falls from 519.7 to 351.7, a similar share of 0.32 that takes until loop 11. Confidence intervals
come from 1{,}000 paired bootstrap resamples over sentences.

\subsection{Depth Grant and Exit Rules}
A token's \emph{oracle-needed} loop is the first $t \le T$ at which its NLL comes within
$\delta = 0.05$ nats of its minimum over $t \le T$ and stays there. The \emph{allocated} loop is the
loop at which an exit rule fires. The \emph{allocation ratio} of a language is its mean allocated
loop over its mean needed loop, and the \emph{retained gain} of a policy is
$(\sentnll_1 - \sentnll_{\text{policy}})/\dnll$, the share of the language's depth gain that the
policy keeps. A ratio asks how many loops a language is given, whereas retained gain asks what those
loops are worth to it; Section~\ref{sec:exit-huginn} shows that the two can disagree.

For Ouro, the gate outputs $\lambda_t = \sigma(g(h_t))$, the exit distribution is
$p_t = \lambda_t\prod_{i<t}(1-\lambda_i)$ with the remaining mass on the final loop, and the
Q-exit rule stops at the first loop whose cumulative exit probability reaches $q$. Ouro's released
configuration sets this threshold to 1, which never exits early; we use $q=0.5$, the most
aggressive pre-registered value, as the reference setting.

For Huginn and \rllama\ we use the released zero-shot criteria: the KL divergence between
successive output distributions below a threshold (reference $5\cdot10^{-4}$), the argmax unchanged
for $n$ consecutive loops (Huginn's default $n=5$), or the entropy change below a threshold. All
exits are simulated per token under teacher forcing from a single pass, an approximation validated
against true early-exit generation in Appendix~\ref{app:exitapprox}.

\subsection{Fertility Controls}
Yoruba's sentences in Fig.~\ref{fig:idea} are three times as long in tokens as English's, so any
difference in depth could belong to the tokeniser rather than to the language. An effect therefore
counts as a property of the language only if it survives four controls: (i) the sentence-level
parallel loss above; (ii) a token-level regression of the oracle-needed loop on resource class,
exposure, tokens per word, a byte-fragment flag, word-initial position and position in the
sentence, with the final-loop NLL bin matching difficulty; (iii) a comparison of each language's
best- and worst-tokenised sentences; and (iv) the within-script contrasts. The pre-registered form
of (iii), a subset of sentences whose token parity with English lies in $[0.8, 1.25]$, proved empty
(Section~\ref{sec:fertility}).

\subsection{Native-Head Lens}
The lens reads intermediate states through each model's own head, so it needs no trained probe and
avoids the known unreliability of the plain logit lens on Huginn \citep{latentcot2025}. For Ouro we
also read every layer inside every loop through the same head, and for the dense controls we apply
the final norm and unembedding to every layer. The prompts follow \citet{wendler2024llamas}: word
translation and repetition over 92 concepts, with eight source languages (de, en, fr, hi, ja, ru,
sw, zh) and seven targets (all but fr). English is said to lead at a readout when the English word
is more probable than the target-language word and holds at least 5\% probability.

\section{Experimental Setup}
\label{sec:setup}

This section describes the systems evaluated, the evaluation protocol and the implementation.

\subsection{Systems Evaluated}
\textbf{Looped models.} Ouro-1.4B and Ouro-2.6B are read at loops 1--4, Huginn-0125 at loops
1--32 and \rllama-16 at loops 1--16, so every loop up to the trained depth is observed.

\noindent\textbf{Exit policies.} For Ouro, the Q-exit rule at $q \in \{0.5, 0.6, 0.7, 0.8, 0.9,
0.95\}$; for Huginn and \rllama, five KL thresholds, five entropy-change thresholds and argmax
stability over $n \in \{2,3,4,5,8\}$ loops. Every policy is scored against the per-token oracle.

\noindent\textbf{Calibrated exits.} One KL threshold, or one minimum-depth floor, per language,
chosen on the 200 dev sentences as the cheapest setting whose retained gain matches English's under
the global threshold, and then evaluated on devtest.

\noindent\textbf{Dense controls.} Qwen3-1.7B-Base and Llama-3.2-1B, read layer by layer for the
lens only.

\subsection{Evaluation Protocol}
Definitions, grids, the oracle tolerance, the calibration target and the statistical tests were
fixed in a pre-registration before the full run (Appendix~\ref{app:prereg}). A pilot on Ouro-1.4B
and Huginn, with seven languages, 200 FLORES+ sentences and 100 Belebele questions each, tested
three decision criteria: a positive depth gain, a convergence or allocation difference from English,
and Belebele accuracy of at least 35\% in three non-English languages. The pilot returned NARROW,
because the comprehension criterion failed on 100 questions, so MultiBLiMP was added as planned and
Belebele was kept on the full question set. Appendix~\ref{app:deviations} lists every departure from
the pre-registered protocol.

Belebele is evaluated zero-shot at every readout, on 900 questions per language for Ouro and 300
for Huginn and \rllama. Five-shot Belebele is run for Ouro and \rllama\ on a fixed 300-question
subset, minus the 6--8 questions that share a passage with the five examples (292--294 per
language). Huginn is excluded from five-shot because the prompts exceed its 4{,}096-token context
in many languages.

\subsection{Implementation Details}
All models are run in bfloat16 through Hugging Face Transformers with their released modelling code
and pinned revisions, on NVIDIA A100 80\,GB GPUs; the full run used 33.5 GPU-hours. The token-level
regression samples 20{,}000 tokens per language and model with ten final-loop NLL bins. The
pre-registered mixed-effects model was degenerate, so the regression is fitted by OLS with
sentence-clustered standard errors (Appendix~\ref{app:deviations}).

\section{Experiments and Results}
\label{sec:results}

In this section we follow the question of Fig.~\ref{fig:idea} from need to grant. We first ask how
much depth each language needs and how quickly it is used, then whether the answer survives the
fertility controls and reflects understanding, and finally what the exit rules grant, whether
calibration closes the gap, and where English appears inside the loops.

\subsection{Depth Need by Resource Class}
\label{sec:need}

\begin{figure*}[t]
  \centering
  \includegraphics[width=\textwidth]{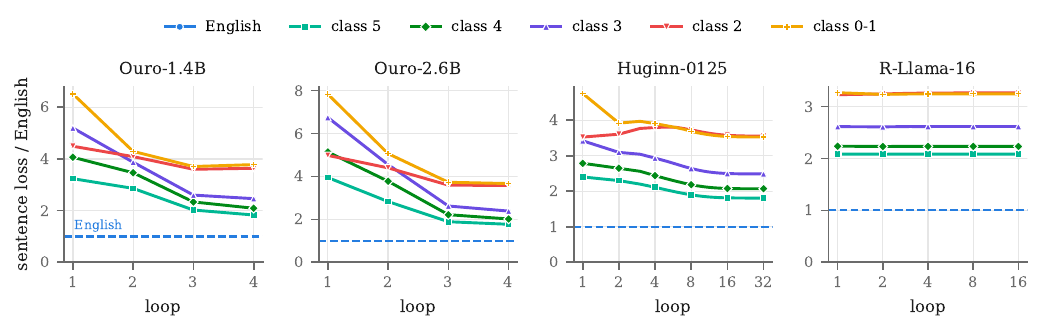}
  \caption{Sentence loss relative to English across loops}
  \label{fig:gap}
\end{figure*}

\begin{table}[t]
\centering
\caption{Depth need by resource class; per model, the slowest class, the smallest gain share and
the widest final gap in bold (\rllama\ excluded)}
\label{tab:need}
\footnotesize
\resizebox{\columnwidth}{!}{\input{tables/tab_need}}
\end{table}

Depth need asks whether the loops lower the loss of a language at all, and by how much. As shown in
Table~\ref{tab:need}, which gives class means over languages, every model has $\dnll > 0$ with a
bootstrap interval excluding zero in all 29 languages. On Ouro-1.4B and Huginn the loops remove 33\%
of English sentence loss, and on Ouro-2.6B 20\%, but they remove 42--71\% for the non-English
classes on Ouro and 31--51\% on Huginn. The difference lies in the starting point: English begins
from a much better first loop, so it has less left to gain. \rllama\ is the exception throughout,
as its loops remove only 3--4\% of loss in any language. The evidence on Ouro and Huginn
therefore runs against depth futility.

Because the gain is larger elsewhere, depth narrows the loss gap to English (Fig.~\ref{fig:gap},
where the dashed blue line is English, and the last column of Table~\ref{tab:need}). On Ouro-2.6B
the class-0--1 languages fall from 7.8 to 3.7 times English's sentence loss between loop 1 and loop
4, and class 3 from 6.8 to 2.4 times. The narrowing is smallest for class 2, the class with the
lowest gain share on every model; on Huginn its ratio does not fall at all, staying at 3.5 times.
Depth therefore equalises loss, but least for the languages furthest behind.

\subsection{Convergence Speed}
\label{sec:convergence}

\begin{figure}[t]
  \centering
  \includegraphics[width=\linewidth]{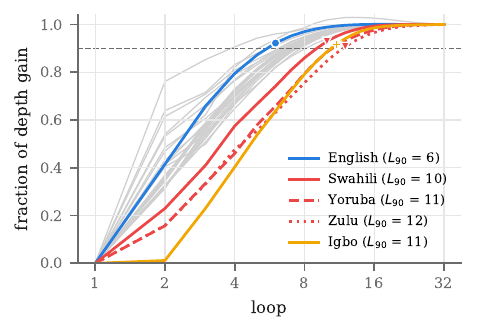}
  \caption{Fraction of depth gain reached on Huginn-0125}
  \label{fig:huginn}
\end{figure}

A larger gain need not arrive at the same speed, and speed is what an exit rule acts on. On Huginn,
English reaches 90\% of its gain at loop 6 and most languages at loop 7 or 8, but the low-resource
Latin-script languages are slower: Swahili at loop 10, Yoruba and Igbo at 11, and Zulu at 12
(Fig.~\ref{fig:huginn}, where grey lines show the other 24 languages). The 95\% bootstrap intervals
are a single loop for English, Yoruba, Igbo and Zulu, and loops 9--10 for Swahili. Low-resource
languages in their own scripts are not slow, with Amharic at 7, Telugu at 6 and Sinhala at 4, so
across all 29 languages $\Lninety$ is unrelated to exposure (Spearman $\rho = 0.05$).

Hausa (class 2, Latin script, $\Lninety = 6$) is the one fast low-resource Latin-script language,
and it also has the smallest gain among them ($\dnll = 58$ nats against 113--168 for the others).
On Ouro, with only four loops, every $\Lninety$ lies between 2 and 4, and lower-exposure languages
converge slightly earlier ($\rho = -0.73$ on Ouro-1.4B and $-0.43$ on Ouro-2.6B) because their
curves are front-loaded. The within-script contrasts agree: on Huginn, Nepali converges one loop
after Hindi (9 against 8) and Ukrainian with Russian (8 and 8), while on Ouro all four sit at
loop 3. The convergence tax is therefore script-specific rather than general.

\subsection{Fertility Controls}
\label{sec:fertility}
The slow languages of Fig.~\ref{fig:huginn} are also the ones whose sentences cost the most tokens,
so the controls of Section~\ref{sec:method} decide whether the delay belongs to the language. The
token-level regression (Appendix~\ref{app:regression}) finds large and significant class and
exposure terms. However, these terms vary only between languages, so their token-level standard
errors overstate the evidence: across the 29 languages, the mean oracle-needed loop correlates only
weakly with exposure ($|\rho| \le 0.17$ for every model). The language-level claims therefore rest
on per-language $\dnll$ and $\Lninety$ rather than on regression coefficients. The token-level terms
remain informative, as byte-fragment tokens need fewer loops than whole-word tokens on Ouro and
Huginn ($-0.57$ loops on Huginn), so fertility does not by itself create depth need.

The pre-registered fertility-matched subset turned out to be empty. The tokenisers are so
English-centric that non-English sentences need a median 3.4--3.8 times English's tokens, and only
0--14 sentences per language fall in the $[0.8, 1.25]$ parity window. We therefore split each
language's sentences into terciles by parity instead. $\Lninety$ is identical in the lowest- and
highest-parity terciles for 28 of 28 languages on Ouro-1.4B, 27 on Ouro-2.6B and 20 on Huginn, with
the rest differing by one loop, and the slow Latin-script languages stay slow in their
best-tokenised tercile (Huginn: Swahili 9, Yoruba 10, Igbo 11, Zulu 12). Convergence speed is thus a
property of the language rather than of how many tokens a sentence costs.

\subsection{Comprehension and Grammaticality}
\label{sec:comprehension}

\begin{figure*}[t]
  \centering
  \includegraphics[width=\textwidth]{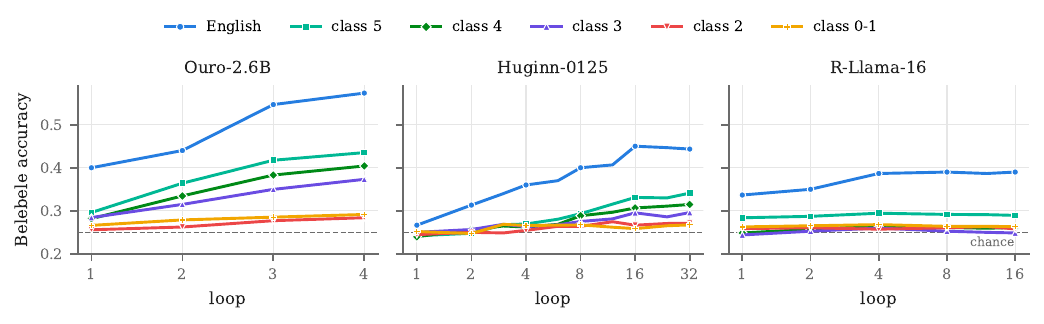}
  \caption{Belebele zero-shot accuracy across loops}
  \label{fig:belebele}
\end{figure*}

A lower loss, however, need not mean better understanding. On Belebele (Fig.~\ref{fig:belebele},
where the dashed line marks chance), Ouro-2.6B reaches at least 35\% in 16 of the 28 non-English
languages at loop 4, against 13 for Ouro-1.4B, 5 for Huginn and none for \rllama. Its gains with
depth come from classes 3--5: class 3 rises from 28\% at loop 1 to 37\% and class 5 from 30\% to
43.5\%, whereas classes 2 and 0--1 stay at 26--29\% at every loop. The comprehension criterion that
failed in the pilot on 100 questions is therefore passed comfortably by Ouro on the full 900.

\begin{table}[t]
\centering
\caption{Belebele accuracy (\%), zero- versus five-shot; values of at least 35\%, the
pre-registered comprehension criterion, in bold}
\label{tab:belebele}
\footnotesize
\input{tables/tab_belebele}
\end{table}

Five in-context examples do not change the picture (Table~\ref{tab:belebele}, where class means
exclude English). On the same questions, five-shot prompting adds 1.8--7.5 points at loop $T$ for
English and classes 3--5 of both Ouro models, but at most 1.2 points for classes 2 and 0--1.
\rllama\ stays within 6.5 points of chance outside English with or without examples, so its failure
is not an artefact of the prompt format.

Grammatical competence behaves differently. Loops raise MultiBLiMP minimal-pair accuracy in all 14
languages on both Ouro models and in 13 of 14 on Huginn, where only Bengali, with 21 pairs, falls
(Appendix~\ref{app:multiblimp}). The mean rises from 66\% to 83\% on Ouro-1.4B, from 68\% to 85\% on
Ouro-2.6B and from 58\% to 79\% on Huginn, and Amharic (class 2) reaches 98\% after four loops on
both Ouro models. On \rllama\ it rises only from 73\% to 75\%. Loops therefore sharpen form in almost
every language, but meaning only in languages the model already reads.

\subsection{Adaptive Exit on Ouro}
\label{sec:exit}
With depth need established, the remaining question is what the exit rules grant. On Ouro, at
$q = 0.5$ the gate uses 3.67 of 4 loops on Ouro-1.4B and 3.61 on Ouro-2.6B, and every language
keeps at least 99.8\% of its depth gain (Appendix~\ref{app:exit}). Allocation ratios lie between
0.90 and 1.26 and do not depend on exposure ($\rho = -0.27$, $p = 0.15$ and $\rho = -0.30$,
$p = 0.11$). Higher $q$ moves the gate towards the full four loops, which it reaches from $q = 0.8$.
The gate is thus fair in the current panel, but only because it rarely exits: it saves at most 10\%
of compute.

\subsection{Adaptive Exit on Huginn and \rllama}
\label{sec:exit-huginn}

\begin{figure*}[t]
  \centering
  \includegraphics[width=\textwidth]{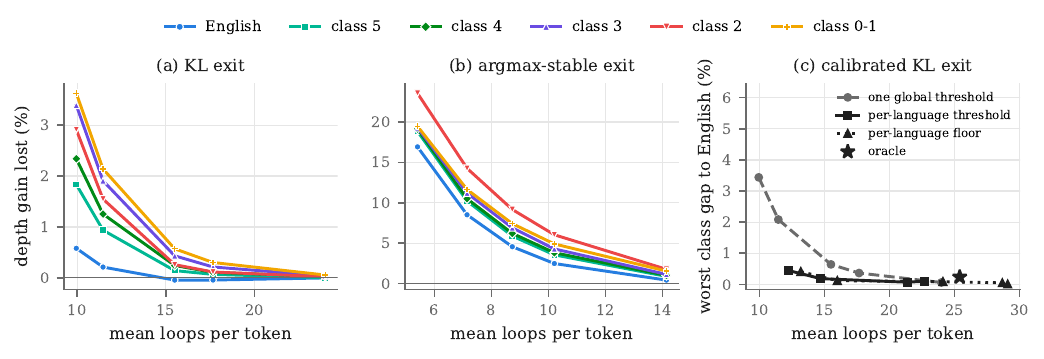}
  \caption{Cost of adaptive exit on Huginn-0125}
  \label{fig:exit}
\end{figure*}

Huginn's zero-shot criteria save much more compute, as the reference KL threshold uses 17.7 of 32
loops, and the savings are not shared equally. Fig.~\ref{fig:exit}a and~b plot the share of each
class's depth gain lost against mean loops per token, for the five KL thresholds and the five
argmax lengths. At every setting, English (blue) loses the smallest share and the lower-resource
classes more. At Huginn's default argmax rule ($n = 5$, 10.2 loops on average), English loses 2.5\%
of its depth gain, class 5 3.6\%, class 3 4.3\% and class 2 6.0\%, with Yoruba, the language of
Fig.~\ref{fig:idea}, the worst of all. At the most aggressive KL threshold ($10^{-2}$, 9.9 loops),
English loses 0.6\% and class 0--1 3.6\%.

The gap is invisible in allocation ratios. At the reference KL threshold, English receives the
smallest fraction of its needed loops (0.62, against 0.62--0.73 for the classes), so a ratio-based
audit would call the rule fair. The difference lies in what the denied loops are worth: a loop
withheld from a lower-resource token removes more of its gain, so the gap appears only in retained
gain.

\rllama\ shows no such gap. Every \rllama\ policy retains at least 89.9\% of a depth gain that is
itself only 3--4\% of loss, so no exit costs more than 0.5\% of sentence loss, and several policies
retain more than 100\%. Its recurrence is too weak for the exit question to matter.

\subsection{Per-Language Exit Calibration}
\label{sec:fix}
If the tax comes from one threshold serving every language, the natural remedy is one threshold per
language. Fig.~\ref{fig:exit}c compares one global KL threshold with per-language thresholds and
per-language minimum-depth floors, both calibrated on 200 dev sentences and evaluated on devtest, by
the worst class gap to English against mean loops per token. Both calibrated policies dominate the
global threshold. At about 12 loops per token, the global threshold ($5\cdot10^{-3}$, 11.5 loops)
leaves the worst class 2.1\% of its gain behind English, whereas per-language thresholds (12.2
loops) leave 0.45\%, a 78\% reduction for 7\% more compute.

Against the global threshold with the same target ($10^{-2}$, 9.9 loops), the gap falls from 3.4\%
to 0.45\% for 23\% more compute. Calibration needs only unlabelled monolingual text, so it can be
applied to any language with a few hundred sentences.

\subsection{Latent English in the Loops}
\label{sec:lens}

\begin{figure*}[t]
  \centering
  \includegraphics[width=\textwidth]{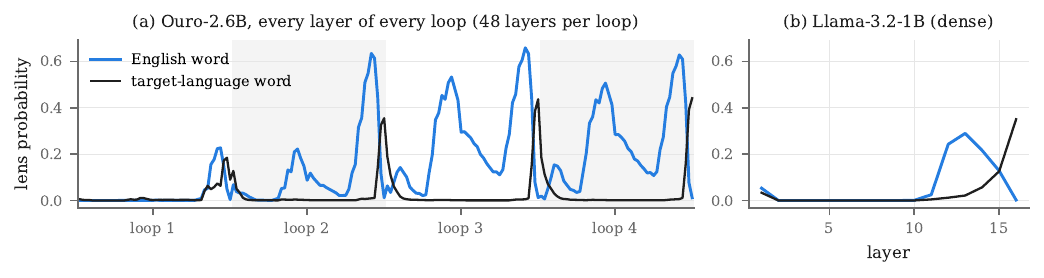}
  \caption{Lens probability of the English and target-language words}
  \label{fig:lens}
\end{figure*}

The results so far describe how much depth each language receives; the lens asks what the model
does with it. Read at loop boundaries, the looped models show almost no English pivot. In the
translation task, the English word leads the target word at some loop before the last in only
3--6\% of items on Ouro, Huginn and \rllama, whereas the dense controls, read layer by layer, show
the pattern of \citet{wendler2024llamas} in 67\% of items on Llama-3.2-1B and 57\% on Qwen3-1.7B. In
the repetition task, no looped model leads with English in more than 3\% of items, against 24.5\%
and 23.7\% for the dense controls.

Reading Ouro's layers inside each loop reverses the picture. Fig.~\ref{fig:lens}a plots the mean
probability of the English word (blue) and the target-language word at every layer of every loop of
Ouro-2.6B, and Fig.~\ref{fig:lens}b the same for the dense Llama-3.2-1B. English leads in 85\% of
items on Ouro-1.4B and 93\% on Ouro-2.6B, with mean English probability reaching 0.66 at layer 44
of loop 3, where the target word has 0.005. The pivot recurs in each of loops 2--4, and the target
language takes over only in each loop's final layers. Ouro therefore does not drift away from
English as it loops; rather, it passes through English inside every pass of the shared block. The
cores of Huginn and \rllama\ can only be read at iterates in the current work, so whether they show
the same within-pass pattern remains open.

\subsection{Assumptions and Limitations}
\label{sec:limits}
Three of the four looped models are English-centric, so most results describe out-of-distribution
behaviour, and no multilingual-trained looped model with an exit gate is available. The models are
small (1.4--3.5B parameters), and FLORES+ and Belebele are translated, so translation artefacts may
affect them. Exits are simulated under teacher forcing; on Ouro-1.4B the mean token NLL differs by
only 0.0004 nats from true early-exit generation (Appendix~\ref{app:exitapprox}), but the check was
not repeated for Huginn.

Joshi classes are coarse, and resource class, script and exposure are partly confounded in a
29-language panel. MultiBLiMP has few pairs for some languages (21 for Bengali and 112 for Amharic)
and covers only one class-2 language, and Belebele used 300 rather than 900 questions for Huginn and
\rllama.

\section{Conclusion and Future Scope}
\label{sec:conclusion}

In this work, we investigated how looped language models spend their recurrence across languages,
measuring the depth need and depth grant of Ouro-1.4B, Ouro-2.6B, Huginn-0125 and \rllama-16 in 29
languages across six resource classes. Every loop was read through the model's own output head on
parallel FLORES+, Belebele and MultiBLiMP data, under a pre-registered protocol with four controls
for tokenisation.

Experimental results demonstrate that depth matters more outside English: the loops remove 31--71\%
of sentence loss for the non-English classes against 20--33\% for English, and low-resource
Latin-script languages such as Yoruba converge later on Huginn, even in their best-tokenised
sentences. Loops sharpen grammaticality almost everywhere but comprehension only where the model
already reads the language. Although Ouro's gate shows no language gap, Huginn's zero-shot exits
forgo more of the depth gain for every lower-resource class, and per-language thresholds calibrated
on 200 unlabelled sentences reduce the worst class gap from 2.1\% to 0.45\% for 7\% more compute.

Future work will focus on looped models trained on multilingual data with a learned exit gate,
which would separate the effect of the exit rule from that of English-centric training. We also aim
to read the cores of Huginn and \rllama\ within each iteration, to validate the teacher-forced exit
approximation on Huginn, and to train exit gates with a per-language objective. Finally, depth
curves and exit costs should be reported per language, rather than as one English or pooled
average, before adaptive depth is used to save compute.

\bibliographystyle{icml2027}
\bibliography{references}

\appendix
\onecolumn
\raggedbottom

\section{Deviations from the Pre-Registered Protocol}
\label{app:deviations}
\begin{itemize}
  \item \textbf{Pilot decision.} The pilot returned NARROW: criteria (a) and (b) held, (c) did not
  (Belebele reached 35\% in fewer than three non-English languages on 100 questions). We kept
  Belebele on the full question set and added MultiBLiMP as planned; the full run passes (c) for Ouro.
  \item \textbf{Regression.} The pre-registered mixed-effects model with a sentence random intercept
  was degenerate in all five fits (random-intercept variance at the boundary of zero). We report OLS with the same fixed effects and
  sentence-clustered standard errors; with zero random-intercept variance the mixed model's fixed
  effects reduce to these.
  \item \textbf{Fertility-matched subset.} The pre-registered parity window $[0.8, 1.25]$ holds
  0--14 sentences per non-English language, too few to estimate $\Lninety$. We replaced it with a
  within-language comparison of the lowest and highest parity terciles (Section~\ref{sec:fertility}).
  \item \textbf{Five-shot Belebele.} Added after the zero-shot run, on a fixed 300-question subset,
  for Ouro and \rllama\ only (Huginn's context is too short).
  \item \textbf{Belebele sample size.} 900 questions for Ouro, 300 for Huginn and \rllama, to fit the
  compute budget.
\end{itemize}

\section{Pre-Registered Protocol}
\label{app:prereg}
These choices were fixed before any measurement, in a configuration file that will be released with the code.

\paragraph{Definitions.} Sentence-level NLL, $\dnll$, $\Lninety$, oracle-needed loop, allocated
loop and allocation ratio as in Section~\ref{sec:method}, with $T$ the trained depth. Retained gain
of a policy: $(\sentnll_1 - \sentnll_{\text{policy}})/(\sentnll_1 - \sentnll_T)$. Exposure: full-depth
sentence NLL in bits per character.

\paragraph{Grids.} Oracle tolerance $\delta \in \{0.02, \mathbf{0.05}, 0.1\}$ nats. Ouro Q-exit
$q \in \{0.5, 0.6, 0.7, 0.8, 0.9, 0.95\}$. Huginn and \rllama: KL and entropy-change thresholds
$\{10^{-4}, 5\cdot10^{-4}, 10^{-3}, 5\cdot10^{-3}, 10^{-2}\}$; argmax stable for
$n \in \{2,3,4,5,8\}$ loops.

\paragraph{Calibration.} Per-language thresholds and minimum-depth floors are chosen on 200
FLORES+ dev sentences as the cheapest setting whose retained gain matches English's under the
global threshold, then evaluated on devtest.

\paragraph{Statistics.} 1{,}000 paired bootstrap resamples over sentences (95\% percentile
intervals); Holm correction over the 28 non-English contrasts; the regression uses 20{,}000
sampled tokens per language and model, with ten final-loop NLL bins.

\paragraph{Pilot decision rules.} Pilot: Ouro-1.4B and Huginn-0125 on eng, fra, cmn, hin, swh,
amh and yor (200 FLORES+ sentences and 100 Belebele questions each).
\begin{enumerate}[label=(\alph*)]
  \item $\dnll > 0$ with a CI excluding 0 in $\ge 4$ of the 6 non-English languages, for at least
  one model;
  \item $|\Lninety^{\text{lang}} - \Lninety^{\text{eng}}| \ge 1$ loop (Ouro) or $\ge 2$
  readout-grid positions (Huginn) with a CI excluding 0 in $\ge 2$ languages, or an allocation
  ratio differing from English by $\ge 15\%$ in $\ge 2$ languages;
  \item Belebele accuracy $\ge 35\%$ in $\ge 3$ non-English languages, for at least one model.
\end{enumerate}
\textbf{GO} if all three hold and the depth effect is not confined to \rllama; \textbf{DROP} if
(a) fails for every model and the native-head lens shows no structure; \textbf{NARROW} otherwise.

\section{Validation of the Teacher-Forced Exit Approximation}
\label{app:exitapprox}
Simulated exits read each token's NLL at its exit loop from one teacher-forced pass, in which a token
at loop $t$ attends to the loop-$t$ states of all earlier tokens, including tokens that would already
have exited. In real early-exit generation, earlier tokens are cached at their own exit depth. We decoded 203 FLORES+ sentences (7 per language across all 29)
with Ouro-1.4B in generation mode, one token at a time with each token cached at its exit depth, for
every $q$ in the grid. At $q = 0.5$ the mean token NLL is 1.8635 nats teacher-forced and 1.8631 in
generation mode (32{,}037 tokens); the mean absolute per-token difference is 0.029 nats and 46\% of
tokens differ by less than 0.01 nats. The other values of $q$ give the same picture. The
approximation is unbiased on average for Ouro; we did not repeat the check for Huginn.

\section{Exit Allocation at the Reference Settings}
\label{app:exit}
Table~\ref{tab:exit} gives, by class and at each model's reference exit setting, the mean needed
and allocated loops, the allocation ratio, the retained depth gain and the excess sentence NLL over
full depth in nats. A retained gain above 100\% means that the exit loop is better than full depth.
\begin{table}[H]
\centering
\caption{Exit allocation by resource class; the lowest retained gain per model in bold}
\label{tab:exit}
\small
\input{tables/tab_exit}
\end{table}

\section{MultiBLiMP}
\label{app:multiblimp}
\begin{table}[H]
\centering
\small
\caption{MultiBLiMP minimal-pair accuracy (\%) at loop 1 and at the trained depth}
\label{tab:multiblimp}
\input{tables/tab_multiblimp}
\end{table}

\section{Token-Level Regression}
\label{app:regression}
Table~\ref{tab:regression} reports the OLS regression of the token-level oracle-needed loop, with
sentence-clustered standard errors in parentheses, on 20{,}000 tokens per language and 580{,}000 per
model. The model also includes a tokens-per-word missing flag and ten final-loop NLL bins, and class
terms are relative to class 5. Units are loops, so Huginn's coefficients ($T = 32$) are on a larger
scale than Ouro's ($T = 4$). The language-level terms, exposure and class, are identified from only
29 languages (Section~\ref{sec:fertility}).
\begin{table}[H]
\centering
\small
\caption{Token-level regression of the oracle-needed loop}
\label{tab:regression}
\input{tables/tab_regression}
\end{table}

\end{document}

%% file: macros.tex
\newcommand{\sentnll}{\mathrm{NLL}}  
\newcommand{\dnll}{\Delta\mathrm{NLL}}
\newcommand{\Lninety}{L_{90}}

\newcommand{\rllama}{R-Llama}

%% file: figures/fig_idea.tex
\begin{tikzpicture}[x=1cm,y=1cm,font=\scriptsize,
  chip/.style={draw=#1,fill=#1!10,rounded corners=2pt,line width=0.6pt,align=center,
    inner sep=2pt,minimum height=0.55cm,text width=2.3cm},
  box/.style={draw=inkgrey,fill=paneltint,rounded corners=2pt,line width=0.6pt,align=center,
    inner sep=2.5pt,minimum height=0.62cm},
  call/.style={draw=rulegrey,fill=white,rounded corners=1.5pt,align=left,inner sep=2pt,
    font=\scriptsize},
  arr/.style={-{Stealth[length=3.5pt]},line width=0.6pt,draw=inkgrey}]

  \node[chip=engblue] (en) at (1.2,4.72) {English sentence\\[-1pt]{\tiny median 28 tokens}};
  \node[chip=classtwo] (yo) at (1.2,3.74) {Yoruba translation\\[-1pt]{\tiny median 86 tokens}};
  \node[box,text width=1.6cm] (core) at (4.1,4.22) {shared block\\[-1pt]{\tiny same weights every loop}};
  \node[box,text width=1.9cm] (head) at (6.85,4.22) {model's own head\\[-1pt]{\tiny read after every loop}};
  \draw[arr] (en.east) -- ++(0.25,0) |- (core.west);
  \draw[arr] (yo.east) -- ++(0.25,0) |- (core.west);
  \draw[arr] (core.east) -- (head.west);
  \draw[arr] (core.north east) ++(-0.25,0) .. controls +(0.25,0.55) and +(-0.25,0.55) .. ([xshift=0.25cm]core.north west)
    node[pos=0.5,above,font=\tiny,inkgrey] {loop $t = 1, 2, \dots, T$};
  \draw[arr] (head.south) -- ++(0,-0.38) node[right,font=\tiny,inkgrey,pos=0.6] {loss at loop $t$};

  \def\bw{0.27}\def\dx{0.455}\def\xz{1.62}\def\h{1.02}
  \node[anchor=east,font=\scriptsize\bfseries,engblue] at (\xz-0.18,2.3) {English};
  \node[anchor=east,font=\scriptsize\bfseries,classtwo] at (\xz-0.18,0.73) {Yoruba};
  \pgfmathsetmacro{\xexit}{\xz+5.5*\dx}
  \fill[paneltint] (\xexit,0.42) rectangle (\xz+11.5*\dx,3.28);
  \foreach \v [count=\k] in {0.00,0.41,0.66,0.80,0.87,0.92,0.95,0.97,0.98,0.99,0.99,1.00} {
    \pgfmathsetmacro{\x}{\xz+(\k-1)*\dx}
    \ifnum\k<7
      \fill[engblue] (\x-\bw/2,2.05) rectangle (\x+\bw/2,2.05+\v*\h);
    \else
      \draw[engblue!55,line width=0.5pt] (\x-\bw/2,2.05) rectangle (\x+\bw/2,2.05+\v*\h);
    \fi }
  \foreach \v [count=\k] in {0.00,0.16,0.34,0.46,0.58,0.66,0.73,0.79,0.85,0.88,0.91,0.93} {
    \pgfmathsetmacro{\x}{\xz+(\k-1)*\dx}
    \ifnum\k<7
      \fill[classtwo] (\x-\bw/2,0.48) rectangle (\x+\bw/2,0.48+\v*\h);
    \else
      \fill[pattern=north east lines,pattern color=classtwo] (\x-\bw/2,0.48) rectangle (\x+\bw/2,0.48+\v*\h);
      \draw[classtwo,line width=0.5pt] (\x-\bw/2,0.48) rectangle (\x+\bw/2,0.48+\v*\h);
    \fi
    \node[font=\tiny,inkgrey,anchor=base] at (\x,0.24) {\k}; }
  \draw[inkgrey,line width=0.4pt] (\xz-0.2,2.05) -- (\xz+11.3*\dx,2.05);
  \draw[inkgrey,line width=0.4pt] (\xz-0.2,0.48) -- (\xz+11.3*\dx,0.48);
  \node[font=\tiny,inkgrey,anchor=north] at (\xz+5.5*\dx,0.17) {loop};
  \draw[rulegrey,dashed,line width=0.4pt] (\xz-0.2,2.05+0.9*\h) -- (\xz+11.3*\dx,2.05+0.9*\h);
  \draw[rulegrey,dashed,line width=0.4pt] (\xz-0.2,0.48+0.9*\h) -- (\xz+11.3*\dx,0.48+0.9*\h);
  \node[font=\tiny,inkgrey,anchor=north east] at (\xz-0.2,2.05+0.9*\h) {90\%};
  \node[font=\tiny,inkgrey,anchor=north east] at (\xz-0.2,0.48+0.9*\h) {90\%};
  \draw[ink,line width=0.9pt,dash pattern=on 2.5pt off 1.5pt] (\xexit,0.42) -- (\xexit,3.28);
  \node[call,anchor=west,font=\tiny,inner sep=1.5pt] at (\xexit+0.08,1.78) {$\leftarrow$ exit once English has converged};
  \node[call,anchor=west,text width=1.45cm] at (\xz+11.65*\dx,2.62) {\textcolor{engblue}{\textbf{92\%}} of its\\gain kept};
  \node[call,anchor=west,text width=1.45cm] at (\xz+11.65*\dx,1.02) {\textcolor{classtwo}{\textbf{66\%}} kept;\\the rest is\\the \emph{depth tax}};
\end{tikzpicture}

%% file: figures/fig_pipeline.tex
\begin{tikzpicture}[x=1cm,y=1cm,font=\footnotesize,
  base/.style={rounded corners=2pt,align=center,inner sep=3pt,minimum height=1.12cm},
  data/.style={base,draw=inkgrey,fill=white,line width=0.6pt},
  rel/.style={base,draw=inkgrey,fill=paneltint,line width=0.6pt},
  meas/.style={base,draw=ink,fill=white,line width=1.1pt},
  ctrl/.style={draw=inkgrey,fill=white,rounded corners=2pt,line width=0.6pt,dashed,align=center,
    inner sep=2.5pt,font=\scriptsize},
  arr/.style={-{Stealth[length=4pt]},line width=0.65pt,draw=inkgrey},
  dashline/.style={line width=0.55pt,draw=inkgrey,dashed}]

  \node[data,text width=2.55cm] (in) at (1.45,0) {\textbf{Parallel data}\\FLORES+, Belebele,\\MultiBLiMP};
  \node[draw=engblue,fill=engblue!10,rounded corners=1.5pt,font=\scriptsize,inner sep=1.6pt,anchor=north west]
    (chipen) at ([xshift=1pt,yshift=-3pt]in.south west) {English};
  \node[draw=classtwo,fill=classtwo!10,rounded corners=1.5pt,font=\scriptsize,inner sep=1.6pt,anchor=north west]
    (chipyo) at ([xshift=2pt]chipen.north east) {Yoruba};
  \node[font=\scriptsize,inkgrey,anchor=north west] at ([xshift=1pt]chipyo.north east) {+ 27 more};

  \node[rel,text width=2.35cm] (model) at (4.95,0) {\textbf{Looped model}\\Ouro, Huginn,\\\rllama};
  \draw[arr] ([xshift=-0.4cm]model.north east) .. controls +(0.25,0.7) and +(-0.25,0.7) ..
    ([xshift=0.4cm]model.north west) node[pos=0.5,above,font=\scriptsize,inkgrey] {loop $t = 1, \dots, T$};
  \node[rel,text width=2.75cm] (readout) at (8.35,0) {\textbf{Own output head}\\applied after\\every loop $t$};
  \node[meas,text width=2.35cm] (loss) at (11.75,0) {\textbf{Per-loop loss}\\sentence and\\token NLL at $t$};
  \node[meas,text width=2.95cm] (need) at (15.6,0) {\textbf{Depth need}\\$\dnll$, gain share, $\Lninety$,\\oracle-needed loop};

  \node[ctrl,text width=2.4cm] (lens) at (8.35,-2.05) {\textbf{native-head lens}\\English vs.\ target word,\\Section~\ref{sec:lens}};
  \node[rel,text width=2.35cm] (exit) at (11.75,-2.05) {\textbf{Released exit rule}\\Ouro gate; KL,\\argmax, entropy};
  \node[meas,text width=2.95cm] (grant) at (15.6,-2.05) {\textbf{Depth grant}\\allocated loop\\per token};

  \node[ctrl,text width=2.9cm] (cal) at (11.75,-4.05) {\textbf{calibration}\\per-language threshold\\or floor, 200 dev sentences};
  \node[meas,text width=2.95cm] (audit) at (15.6,-4.05) {\textbf{Audit}\\allocation ratio,\\retained gain};
  \node[ctrl,text width=2.95cm,anchor=south] (ctrl) at (15.6,0.95) {\textbf{fertility controls}\\parallel loss, regression,\\parity terciles, scripts};

  \draw[arr] (in) -- (model);
  \draw[arr] (model) -- (readout);
  \draw[arr] (readout) -- (loss);
  \draw[arr] (loss) -- (need);
  \draw[arr] (loss) -- (exit);
  \draw[arr] (exit) -- (grant);
  \draw[arr] (grant) -- (audit);
  \draw[arr] (need.east) -- ++(0.32,0) |- (audit.east);
  \draw[arr,dashed] (cal) -- (exit);
  \draw[dashline] (readout) -- (lens);
  \draw[dashline] (ctrl) -- (need);

  \begin{scope}[shift={(0.35,-4.05)},font=\scriptsize]
    \node[draw=inkgrey,fill=white,rounded corners=1pt,minimum width=0.5cm,minimum height=0.28cm] at (0,0.42) {};
    \node[anchor=west] at (0.35,0.42) {data};
    \node[draw=inkgrey,fill=paneltint,rounded corners=1pt,minimum width=0.5cm,minimum height=0.28cm] at (0,0) {};
    \node[anchor=west] at (0.35,0) {released with the model};
    \node[draw=ink,line width=1.1pt,fill=white,rounded corners=1pt,minimum width=0.5cm,minimum height=0.28cm] at (3.6,0.42) {};
    \node[anchor=west] at (3.95,0.42) {measured here};
    \node[draw=inkgrey,dashed,fill=white,rounded corners=1pt,minimum width=0.5cm,minimum height=0.28cm] at (3.6,0) {};
    \node[anchor=west] at (3.95,0) {added in the current work};
    \node[anchor=west,inkgrey] at (-0.25,-0.48) {colour marks a language only: \textcolor{engblue}{\textbf{blue}} is always English};
  \end{scope}
\end{tikzpicture}

%% file: tables/tab_need.tex
\begin{tabular}{@{}lrrrr@{}}
\toprule
Group & $\Lninety$ & gain share & NLL/eng, loop 1 & NLL/eng, loop $T$ \\
\midrule
\multicolumn{5}{@{}l}{\textit{Ouro-1.4B} ($T=4$)} \\
\quad English & 3.0 & 0.33 & 1.00 & 1.00 \\
\quad class 5 & \textbf{3.5} & 0.61 & 3.24 & 1.83 \\
\quad class 4 & 3.3 & 0.64 & 4.07 & 2.09 \\
\quad class 3 & 3.2 & 0.67 & 5.20 & 2.46 \\
\quad class 2 & 2.8 & \textbf{0.44} & 4.49 & 3.64 \\
\quad class 0-1 & 2.6 & 0.60 & 6.52 & \textbf{3.78} \\
\multicolumn{5}{@{}l}{\textit{Ouro-2.6B} ($T=4$)} \\
\quad English & 3.0 & 0.20 & 1.00 & 1.00 \\
\quad class 5 & 3.0 & 0.62 & 3.95 & 1.77 \\
\quad class 4 & \textbf{3.1} & 0.67 & 5.14 & 2.02 \\
\quad class 3 & 3.0 & 0.71 & 6.75 & 2.39 \\
\quad class 2 & 2.8 & \textbf{0.42} & 4.98 & 3.58 \\
\quad class 0-1 & 2.8 & 0.61 & 7.83 & \textbf{3.67} \\
\multicolumn{5}{@{}l}{\textit{Huginn-0125} ($T=32$)} \\
\quad English & 6.0 & 0.33 & 1.00 & 1.00 \\
\quad class 5 & 7.2 & 0.50 & 2.40 & 1.81 \\
\quad class 4 & 7.6 & 0.51 & 2.79 & 2.07 \\
\quad class 3 & 7.4 & 0.50 & 3.42 & 2.49 \\
\quad class 2 & \textbf{9.2} & \textbf{0.31} & 3.53 & \textbf{3.55} \\
\quad class 0-1 & 7.4 & 0.47 & 4.75 & 3.53 \\
\multicolumn{5}{@{}l}{\textit{R-Llama-16} ($T=16$)} \\
\quad English & 3.0 & 0.04 & 1.00 & 1.00 \\
\quad class 5 & 3.0 & 0.04 & 2.09 & 2.09 \\
\quad class 4 & 3.0 & 0.04 & 2.24 & 2.23 \\
\quad class 3 & 3.2 & 0.04 & 2.61 & 2.62 \\
\quad class 2 & 2.8 & 0.03 & 3.23 & 3.26 \\
\quad class 0-1 & 2.6 & 0.04 & 3.27 & 3.25 \\
\bottomrule
\end{tabular}

%% file: tables/tab_belebele.tex
\begin{tabular}{@{}llrrrr@{}}
\toprule
 & & \multicolumn{2}{c}{0-shot} & \multicolumn{2}{c}{5-shot} \\
\cmidrule(lr){3-4}\cmidrule(l){5-6}
Model & Group & loop 1 & loop $T$ & loop 1 & loop $T$ \\
\midrule
Ouro-1.4B & English & 34.6 & \textbf{56.2} & \textbf{37.3} & \textbf{62.0} \\
 & class 5 & 27.7 & \textbf{40.0} & 27.4 & \textbf{44.1} \\
 & class 4 & 26.6 & \textbf{36.8} & 26.1 & \textbf{38.6} \\
 & class 3 & 26.5 & 31.5 & 26.8 & 33.6 \\
 & class 2 & 27.2 & 26.7 & 25.9 & 27.6 \\
 & class 0-1 & 26.2 & 25.7 & 25.8 & 26.9 \\
\midrule
Ouro-2.6B & English & \textbf{38.0} & \textbf{60.3} & \textbf{45.9} & \textbf{67.8} \\
 & class 5 & 29.1 & \textbf{42.9} & 28.8 & \textbf{49.7} \\
 & class 4 & 27.7 & \textbf{39.7} & 28.0 & \textbf{44.8} \\
 & class 3 & 26.0 & 34.2 & 25.6 & \textbf{38.4} \\
 & class 2 & 25.0 & 26.8 & 25.6 & 27.0 \\
 & class 0-1 & 26.3 & 27.6 & 26.1 & 28.6 \\
\midrule
R-Llama-16 & English & 34.2 & \textbf{39.7} & \textbf{35.3} & \textbf{45.9} \\
 & class 5 & 28.5 & 29.1 & 27.7 & 31.5 \\
 & class 4 & 25.2 & 26.2 & 25.7 & 27.2 \\
 & class 3 & 24.3 & 24.9 & 25.2 & 25.7 \\
 & class 2 & 25.7 & 25.7 & 25.7 & 26.7 \\
 & class 0-1 & 26.1 & 26.3 & 25.1 & 26.4 \\
\bottomrule
\end{tabular}

%% file: tables/tab_exit.tex
\begin{tabular}{@{}lrrrrr@{}}
\toprule
Group & needed & allocated & ratio & retained (\%) & excess NLL \\
\midrule
\multicolumn{6}{@{}l}{\textit{Ouro-1.4B}, gate, $q=0.5$} \\
\quad English & 3.4 & 3.4 & 0.98 & \textbf{99.96} & 0.02 \\
\quad class 5 & 3.5 & 3.8 & 1.07 & 100.01 & -0.03 \\
\quad class 4 & 3.5 & 3.8 & 1.07 & 99.99 & 0.03 \\
\quad class 3 & 3.5 & 3.7 & 1.06 & 99.99 & 0.04 \\
\quad class 2 & 3.7 & 3.8 & 1.00 & 100.03 & -0.11 \\
\quad class 0-1 & 3.3 & 3.4 & 1.03 & 100.07 & -0.50 \\
\multicolumn{6}{@{}l}{\textit{Ouro-2.6B}, gate, $q=0.5$} \\
\quad English & 3.3 & 3.2 & 0.98 & \textbf{99.80} & 0.04 \\
\quad class 5 & 3.4 & 3.6 & 1.08 & 100.00 & -0.02 \\
\quad class 4 & 3.4 & 3.7 & 1.09 & 99.99 & 0.01 \\
\quad class 3 & 3.4 & 3.7 & 1.09 & 100.00 & -0.01 \\
\quad class 2 & 3.7 & 3.6 & 0.99 & 100.01 & -0.01 \\
\quad class 0-1 & 3.2 & 3.4 & 1.06 & 100.11 & -0.62 \\
\multicolumn{6}{@{}l}{\textit{Huginn-0125}, KL, $5\cdot10^{-4}$} \\
\quad English & 25.4 & 15.7 & 0.62 & 100.04 & -0.02 \\
\quad class 5 & 24.9 & 18.0 & 0.73 & 99.93 & 0.11 \\
\quad class 4 & 25.2 & 18.3 & 0.73 & 99.89 & 0.20 \\
\quad class 3 & 23.8 & 16.3 & 0.69 & 99.79 & 0.54 \\
\quad class 2 & 28.9 & 20.6 & 0.71 & 99.89 & 0.35 \\
\quad class 0-1 & 24.6 & 15.3 & 0.62 & \textbf{99.70} & 0.80 \\
\multicolumn{6}{@{}l}{\textit{R-Llama-16}, KL, $5\cdot10^{-4}$} \\
\quad English & 12.4 & 6.9 & 0.55 & 100.49 & -0.02 \\
\quad class 5 & 12.6 & 7.6 & 0.60 & 100.84 & -0.07 \\
\quad class 4 & 12.3 & 7.5 & 0.61 & 100.57 & -0.06 \\
\quad class 3 & 11.4 & 6.9 & 0.60 & 100.44 & -0.05 \\
\quad class 2 & 13.4 & 7.6 & 0.56 & 101.14 & -0.01 \\
\quad class 0-1 & 11.2 & 6.1 & 0.55 & \textbf{100.30} & -0.00 \\
\bottomrule
\end{tabular}

%% file: tables/tab_multiblimp.tex
\begin{tabular}{@{}lrrrrrrrrr@{}}
\toprule
 & & \multicolumn{2}{c}{Ouro-1.4B} & \multicolumn{2}{c}{Ouro-2.6B} & \multicolumn{2}{c}{Huginn-0125} & \multicolumn{2}{c}{R-Llama-16} \\
\cmidrule(lr){3-4}\cmidrule(lr){5-6}\cmidrule(lr){7-8}\cmidrule(lr){9-10}
Lang & pairs & 1 & $T$ & 1 & $T$ & 1 & $T$ & 1 & $T$ \\
\midrule
amh\_Ethi & 112 & 92.0 & 98.2 & 93.8 & 98.2 & 76.8 & 97.3 & 70.5 & 75.0 \\
arb\_Arab & 1215 & 70.0 & 74.7 & 73.9 & 77.6 & 54.3 & 72.8 & 73.1 & 73.5 \\
ben\_Beng & 21 & 52.4 & 81.0 & 47.6 & 76.2 & 52.4 & 42.9 & 57.1 & 71.4 \\
deu\_Latn & 2298 & 64.8 & 89.0 & 67.8 & 91.2 & 58.1 & 90.6 & 75.5 & 76.2 \\
eng\_Latn & 770 & 92.9 & 98.8 & 96.9 & 98.7 & 82.5 & 98.6 & 96.0 & 96.9 \\
fra\_Latn & 2548 & 67.5 & 94.1 & 70.8 & 95.4 & 55.1 & 92.7 & 80.2 & 83.7 \\
heb\_Hebr & 2330 & 56.6 & 65.3 & 58.6 & 66.3 & 54.6 & 65.2 & 62.0 & 63.8 \\
hin\_Deva & 1447 & 55.5 & 83.0 & 59.4 & 82.9 & 47.8 & 54.9 & 80.6 & 83.8 \\
ita\_Latn & 2999 & 57.0 & 79.3 & 58.8 & 81.4 & 51.5 & 75.8 & 69.2 & 72.1 \\
por\_Latn & 3048 & 66.7 & 85.7 & 70.0 & 89.2 & 56.9 & 86.0 & 78.2 & 80.0 \\
rus\_Cyrl & 3832 & 56.5 & 80.8 & 57.4 & 84.2 & 52.4 & 84.4 & 62.6 & 64.5 \\
spa\_Latn & 2541 & 72.8 & 91.1 & 76.5 & 91.9 & 60.6 & 89.0 & 83.5 & 84.6 \\
tur\_Latn & 1742 & 66.6 & 74.3 & 65.4 & 75.4 & 61.3 & 72.5 & 68.1 & 68.8 \\
ukr\_Cyrl & 2744 & 57.0 & 70.8 & 57.8 & 76.3 & 51.8 & 76.4 & 59.7 & 62.0 \\
\midrule
mean & & 66.3 & 83.3 & 68.2 & 84.6 & 58.3 & 78.5 & 72.6 & 75.4 \\
\bottomrule
\end{tabular}

%% file: tables/tab_regression.tex
\begin{tabular}{@{}lrrrr@{}}
\toprule
Predictor & Ouro-1.4B & Ouro-2.6B & Huginn-0125 & R-Llama-16 \\
\midrule
exposure (bpc) & -0.010 (0.001) & -0.005 (0.001) & +0.339 (0.013) & -0.292 (0.006) \\
tokens per word & -0.008 (0.000) & -0.004 (0.000) & -0.094 (0.004) & -0.002 (0.004) \\
byte fragment & -0.080 (0.002) & -0.086 (0.003) & -0.565 (0.023) & +0.157 (0.028) \\
word-initial & -0.102 (0.002) & -0.057 (0.002) & +0.395 (0.024) & -0.702 (0.016) \\
relative position & +0.029 (0.003) & +0.135 (0.004) & +2.021 (0.035) & -0.609 (0.024) \\
class 0 (vs 5) & -0.180 (0.007) & -0.108 (0.006) & +0.853 (0.058) & +0.015 (0.043) \\
class 1 & -0.042 (0.003) & +0.012 (0.003) & +0.101 (0.028) & -0.131 (0.024) \\
class 2 & -0.067 (0.003) & -0.045 (0.003) & +0.206 (0.032) & +0.470 (0.021) \\
class 3 & +0.017 (0.003) & +0.093 (0.003) & +0.769 (0.026) & -1.015 (0.023) \\
class 4 & +0.049 (0.002) & +0.090 (0.003) & +0.749 (0.023) & -0.353 (0.018) \\
\bottomrule
\end{tabular}

%% file: paper.bbl
\begin{thebibliography}{24}
\providecommand{\natexlab}[1]{#1}
\providecommand{\url}[1]{\texttt{#1}}
\expandafter\ifx\csname urlstyle\endcsname\relax
  \providecommand{\doi}[1]{doi: #1}\else
  \providecommand{\doi}{doi: \begingroup \urlstyle{rm}\Url}\fi

\bibitem[Ahia et~al.(2023)Ahia, Kumar, Gonen, Kasai, Mortensen, Smith, and
  Tsvetkov]{ahia2023cost}
Ahia, O., Kumar, S., Gonen, H., Kasai, J., Mortensen, D.~R., Smith, N.~A., and
  Tsvetkov, Y.
\newblock Do all languages cost the same? tokenization in the era of commercial
  language models.
\newblock In \emph{Proceedings of EMNLP}, 2023.
\newblock arXiv:2305.13707.

\bibitem[Bandarkar et~al.(2024)Bandarkar, Liang, Muller, Artetxe, Shukla, Husa,
  Goyal, Krishnan, Zettlemoyer, and Khabsa]{bandarkar2024belebele}
Bandarkar, L., Liang, D., Muller, B., Artetxe, M., Shukla, S.~N., Husa, D.,
  Goyal, N., Krishnan, A., Zettlemoyer, L., and Khabsa, M.
\newblock The {B}elebele benchmark: a parallel reading comprehension dataset in
  122 language variants.
\newblock In \emph{Proceedings of ACL}, 2024.

\bibitem[Florez(2026)]{florez2026looped}
Florez, D.
\newblock looped-latent-language-es.
\newblock GitHub repository, 2026.
\newblock github.com/DavidFlorez/looped-latent-language-es.

\bibitem[Geiping et~al.(2025)Geiping, McLeish, Jain, Kirchenbauer, Singh,
  Bartoldson, Kailkhura, Bhatele, and Goldstein]{geiping2025huginn}
Geiping, J., McLeish, S., Jain, N., Kirchenbauer, J., Singh, S., Bartoldson,
  B.~R., Kailkhura, B., Bhatele, A., and Goldstein, T.
\newblock Scaling up test-time compute with latent reasoning: A recurrent depth
  approach.
\newblock \emph{arXiv preprint arXiv:2502.05171}, 2025.

\bibitem[Joshi et~al.(2020)Joshi, Santy, Budhiraja, Bali, and
  Choudhury]{joshi2020state}
Joshi, P., Santy, S., Budhiraja, A., Bali, K., and Choudhury, M.
\newblock The state and fate of linguistic diversity and inclusion in the {NLP}
  world.
\newblock In \emph{Proceedings of ACL}, 2020.

\bibitem[Jumelet et~al.(2025)Jumelet, Weissweiler, Nivre, and
  Bisazza]{jumelet2025multiblimp}
Jumelet, J., Weissweiler, L., Nivre, J., and Bisazza, A.
\newblock {MultiBLiMP} 1.0: A massively multilingual benchmark of linguistic
  minimal pairs.
\newblock \emph{Transactions of the Association for Computational Linguistics},
  2025.
\newblock arXiv:2504.02768.

\bibitem[Kyung et~al.(2025)Kyung, Lee, Chu, Cherukara, Vaddhiparthy, Siddharth,
  Gangadharan, and Kim]{kyung2025energy}
Kyung, K., Lee, G., Chu, S., Cherukara, J.~J., Vaddhiparthy, S. S.~S.,
  Siddharth, T.~A., Gangadharan, D., and Kim, B.
\newblock Towards energy-aware operational decisions for automated guided
  vehicles: A review.
\newblock \emph{ITU Journal on Future and Evolving Technologies}, 6\penalty0
  (2):\penalty0 132--148, 2025.

\bibitem[Lim et~al.(2025)Lim, Aji, and Cohn]{lim2025latent}
Lim, Z.~W., Aji, A.~F., and Cohn, T.
\newblock Language-specific latent process hinders cross-lingual performance,
  2025.
\newblock arXiv:2505.13141.

\bibitem[Lin et~al.(2026)Lin, Guo, Zhu, Ye, and Eshraghian]{allocating2026}
Lin, R., Guo, Y., Zhu, R.-J., Ye, H., and Eshraghian, J.~K.
\newblock Allocating recurrent compute in looped language models, 2026.
\newblock arXiv:2608.18230.

\bibitem[Lu et~al.(2025)Lu, Yang, Lee, Li, and Liu]{latentcot2025}
Lu, W., Yang, Y., Lee, K., Li, Y., and Liu, E.
\newblock Latent chain-of-thought? {D}ecoding the depth-recurrent transformer.
\newblock In \emph{First Workshop on the Application of LLM Explainability to
  Reasoning and Planning at COLM}, 2025.
\newblock arXiv:2507.02199.

\bibitem[McLeish et~al.(2025)McLeish, Li, Kirchenbauer, Kalra, Bartoldson,
  Kailkhura, Schwarzschild, Geiping, Goldstein, and
  Goldblum]{mcleish2025retrofit}
McLeish, S., Li, A., Kirchenbauer, J., Kalra, D.~S., Bartoldson, B.~R.,
  Kailkhura, B., Schwarzschild, A., Geiping, J., Goldstein, T., and Goldblum,
  M.
\newblock Teaching pretrained language models to think deeper with retrofitted
  recurrence, 2025.
\newblock arXiv:2511.07384.

\bibitem[{NLLB Team} et~al.(2022){NLLB Team}, Costa-juss{\`a},
  et~al.]{nllb2022}
{NLLB Team}, Costa-juss{\`a}, M.~R., et~al.
\newblock No language left behind: Scaling human-centered machine translation,
  2022.
\newblock arXiv:2207.04672.

\bibitem[Petrov et~al.(2023)Petrov, La~Malfa, Torr, and
  Bibi]{petrov2023tokenizers}
Petrov, A., La~Malfa, E., Torr, P. H.~S., and Bibi, A.
\newblock Language model tokenizers introduce unfairness between languages.
\newblock In \emph{Advances in Neural Information Processing Systems}, 2023.
\newblock arXiv:2305.15425.

\bibitem[Rhuthik et~al.(2024)Rhuthik, Vaddhiparthy, Kannan, and
  Gangadharan]{rhuthik2024s2p}
Rhuthik, P., Vaddhiparthy, S. S.~S., Kannan, P., and Gangadharan, D.
\newblock {S2P}: Two-stage superpixel algorithm for enhanced lane detection on
  resource constraint edges.
\newblock In \emph{IEEE 14th International Symposium on Industrial Embedded
  Systems (SIES)}, pp.\  148--155, 2024.

\bibitem[Schut et~al.(2025)Schut, Gal, and Farquhar]{schut2025think}
Schut, L., Gal, Y., and Farquhar, S.
\newblock Do multilingual {LLMs} think in {E}nglish?, 2025.
\newblock arXiv:2502.15603.

\bibitem[Son et~al.(2025)Son, Hong, Ko, and Thorne]{mclm2025}
Son, G., Hong, J., Ko, H., and Thorne, J.
\newblock Linguistic generalizability of test-time scaling in mathematical
  reasoning.
\newblock In \emph{Proceedings of ACL}, 2025.
\newblock arXiv:2502.17407.

\bibitem[Tamo et~al.(2026)Tamo, Carlander-Reuterfelt, Rubin, Hong, Wang, and
  Poliannikov]{linguamap2026}
Tamo, J.~B., Carlander-Reuterfelt, D., Rubin, J., Hong, D., Wang, M., and
  Poliannikov, O.
\newblock {LinguaMap}: Which layers of {LLMs} speak your language and how to
  tune them?, 2026.
\newblock arXiv:2601.20009.

\bibitem[Vaddhiparthy et~al.(2025)Vaddhiparthy, {Gokulraj R}, Dasari, and
  Mandava]{vaddhiparthy2025kshemagpt}
Vaddhiparthy, S. S.~S., {Gokulraj R}, Dasari, R.~N., and Mandava, S.
\newblock Technical report on {KshemaGPT}: A multi-agent {LLM} for agriculture
  \& enterprise {AI}.
\newblock TechRxiv preprint; presented at the KDD 2025 Workshop on Agentic AI
  for Enterprise, 2025.

\bibitem[Wang \& Reid(2026)Wang and Reid]{jacobianlens2026}
Wang, W. and Reid, F.
\newblock Looped transformers under the {J}acobian lens: Does the global
  workspace survive recurrence?, 2026.
\newblock arXiv:2609.01924.

\bibitem[Wendler et~al.(2024)Wendler, Veselovsky, Monea, and
  West]{wendler2024llamas}
Wendler, C., Veselovsky, V., Monea, G., and West, R.
\newblock Do llamas work in {E}nglish? on the latent language of multilingual
  transformers.
\newblock In \emph{Proceedings of ACL}, 2024.
\newblock arXiv:2402.10588.

\bibitem[Wu et~al.(2024)Wu, Yu, Yogatama, Lu, and Kim]{wu2024semantichub}
Wu, Z., Yu, X.~V., Yogatama, D., Lu, J., and Kim, Y.
\newblock The semantic hub hypothesis: Language models share semantic
  representations across languages and modalities, 2024.
\newblock arXiv:2411.04986.

\bibitem[Yong et~al.(2025)Yong, Adilazuarda, Mansurov, Zhang, Muennighoff,
  Eickhoff, Winata, Kreutzer, Bach, and Aji]{yong2025crossling}
Yong, Z.-X., Adilazuarda, M.~F., Mansurov, J., Zhang, R., Muennighoff, N.,
  Eickhoff, C., Winata, G.~I., Kreutzer, J., Bach, S.~H., and Aji, A.~F.
\newblock Crosslingual reasoning through test-time scaling, 2025.
\newblock arXiv:2505.05408.

\bibitem[Zhu et~al.(2025)]{zhu2025ouro}
Zhu, R.-J. et~al.
\newblock Scaling latent reasoning via looped language models.
\newblock \emph{arXiv preprint arXiv:2510.25741}, 2025.

\bibitem[Zhu et~al.(2024)Zhu, Liu, Huang, She, Wendler, and Chen]{zhu2024mcd}
Zhu, W., Liu, S., Huang, S., She, S., Wendler, C., and Chen, J.
\newblock Multilingual contrastive decoding via language-agnostic layers
  skipping.
\newblock In \emph{Findings of the Association for Computational Linguistics:
  EMNLP 2024}, pp.\  8775--8782, 2024.

\end{thebibliography}
